\documentclass[conference]{IEEEtran}

\usepackage{cite}
\usepackage{amsmath,amssymb,amsfonts}
\usepackage{algorithmic}
\usepackage{graphicx}
\usepackage{textcomp}
\usepackage{xcolor}

\usepackage{glossaries}
\makeglossaries

\newacronym{odl}{ODL}{on-device learning}
\newacronym{cps}{CPS}{cyber--physical system}
\newacronym{rl}{RL}{reinforcement learning}
\newacronym{ppo}{PPO}{proximal policy optimization}
\newacronym{hil}{HIL}{hardware-in-the-loop}
\newacronym{svd}{SVD}{singular value decomposition}
\newacronym{nn}{NN}{neural network}
\newacronym{mcu}{MCU}{microcontroller}

\glsenableentrycount
\makeglossaries

\usepackage[capitalize]{cleveref}
\usepackage{booktabs}

\usepackage[a4paper, total={184mm,239mm}]{geometry}

\usepackage{eso-pic}\AtBeginDocument{\AddToShipoutPictureBG*{\AtPageUpperLeft{\raisebox{-1.2cm}{\makebox[\paperwidth]{\footnotesize Accepted for publication at the 2027 Design, Automation \& Test in Europe Conference (DATE), Dresden, Germany.}}}}}

\def\BibTeX{{\rm B\kern-.05em{\sc i\kern-.025em b}\kern-.08em
    T\kern-.1667em\lower.7ex\hbox{E}\kern-.125emX}}

\begin{document}

\title{Sparrow: Resource-Efficient On-Device Learning from Limited Outcome Information}

\author{\IEEEauthorblockN{Hongbo Liu, Nasrin Razmi, and Andres Gomez}
\IEEEauthorblockA{\textit{Institute of Computer and Network Engineering} \\
\textit{Technische Universität Braunschweig}\\
Braunschweig, Germany \\
\{hongbo.liu, n.razmi, andres.gomez\}@tu-braunschweig.de}
}

\maketitle

\begin{abstract}

On-device learning enables cyber-physical systems to adapt to post-deployment changes in the physical environment. 
A key challenge is to recover performance from limited learning information while keeping adaptation state and computation small.
We present Sparrow, a resource-aware algorithm-system co-design framework that represents physical behavior through an application-defined categorical distribution and maps desired probability-mass redistribution to controller-parameter updates through local sensitivity.
Restricted update scope and intermittent updates reduce adaptation overhead.
We evaluate Sparrow on three control benchmarks and in hardware-in-the-loop.
In a simulated driving benchmark, Sparrow remains within 4.14 percentage points of a reward-based reinforcement learning baseline in mean success across tested event budgets, while the baseline requires 78.6 times as much accounted adaptation-state memory. 
With actor inference and complete adaptation computation on an STM32L476RG microcontroller, success increases from 57.1\% to 81.5\%.

\end{abstract}


\section{Introduction}

\cGls{odl} extends \cglspl{cps} beyond fixed inference by enabling \cgls{nn} parameters to be updated on-device post-deployment.
For \cglspl{cps}, interaction with the physical environment during operation provides information that can support adaptation as conditions change.
However, physical experience available for learning may be limited, while adaptation must operate within the memory and computational constraints of the deployed device.
In this regard, post-deployment adaptation must use available physical information efficiently without incurring substantial runtime overhead.

Prior work in robotics, \cgls{rl}, and adaptive control has demonstrated adaptation through physical interaction under changing operating conditions~\cite{smith2022keep,wu2023daydreamer,nagabandi2019adapt,pan2026learning,domberg2026selfadapting,xing2026continual}.
Such approaches often rely on stored experience, auxiliary value or dynamics models, online optimization, or prior knowledge of the system dynamics, all of which can increase adaptation state and computation.
In parallel, resource-aware learning approaches have reduced the cost of \cgls{odl} on constrained devices.
These two lines of work address complementary aspects of the problem, with one focusing on adaptation from the physical interaction and the other on resource-efficient \cgls{odl}.

Meeting both requirements on highly constrained devices calls for an adaptation mechanism that limits stored state and update computation without discarding the information or parameter flexibility needed for performance recovery.
This matters especially when physical experience is limited and runtime models or extensive stored data are impractical.

This work considers post-deployment adaptation under shifts in the physical environment, where learning relies only on information collected through interaction with the environment.
In this setting, continued access to auxiliary supervisory signals, such as external ground-truth labels, dense per-step rewards, or explicit models of the changed physical dynamics, is not assumed.
The challenge is thus to extract sufficient adaptation gains from this limited learning information to recover performance.
Meanwhile, the adaptation state and computational requirements must remain small for highly resource-constrained devices, including a \cgls{mcu}.

Information collected from the physical environment does not directly indicate how the \cgls{nn} parameters should be updated.
The system needs to convert this information to parameter-relevant learning information and map changes in observed behavior to changes in the underlying parameters.
However, in \cgls{odl}, constructing this learning information introduces additional memory and computational costs beyond those required for the parameter update itself.
The processes must be implemented within the deployed device's limited resources.

We present Sparrow, a resource-aware algorithm-system co-design framework that represents physical behavior using an application-defined categorical distribution and specifies desired adaptation by redistributing its probability mass.
Sparrow determines \cgls{nn} parameter updates from the local sensitivity of system behavior with respect to parameter changes.
To reduce adaptation overhead, Sparrow restricts the parameters being updated, maintains sufficient statistics online, and performs parameter updates intermittently.
We evaluate Sparrow on three control benchmarks and in an STM32L4 \cgls{hil} implementation.
With the complete adaptation process running on the \cgls{mcu}, success increases from 57.1\% to 81.5\%.
On the STM32L4, the implementation requires a conservative peak SRAM footprint of 54,248 B and draws an average power of $58.777\pm0.150$~mW during a complete parameter update.

Our contributions are threefold.
First, we demonstrate post-deployment performance recovery from limited information acquired through physical interaction under tight memory and computational constraints.
Second, we introduce an outcome-space adaptation formulation that represents desired adaptation as probability-mass redistribution and maps it to \cgls{nn} parameter updates through local sensitivity.
Third, we develop a resource-aware realization of this formulation and demonstrate end-to-end adaptation on an STM32L4, including closed-loop recovery in \cgls{hil} evaluation.

\section{Related Work}

Resource-constrained \cgls{odl} supports online and continual model updates, building on earlier work in lightweight fine-tuning.
Existing works reduce local training cost through frozen or selective parameter updates, sparse backpropagation, compile-time graph optimization, and hardware-aware update selection~\cite{cai2020tinytl,lin2022ondevice,zhu2023pockengine,kwon2024tinytrain,date2022xst,date2026loraedge}.
Continual and online learning approaches further reduce storage costs and support streaming updates~\cite{ren2021tinyol,2023LifeLearner,date2023chameleon,date2024ofscil,date2025condensation}.
A related challenge is deployment-time supervision.
TinyOL supports supervised and unsupervised online learning~\cite{ren2021tinyol}, while Self-Train and Training on the Fly replace unavailable deployment labels with self-supervised objectives~\cite{2022selftrain,2024onthefly}.
These works address computational and supervisory requirements of post-deployment learning, but not controller recovery from finite physical outcomes.

Robotics and \cgls{rl} provide complementary approaches for learning from physical interaction.
Self-supervised and autonomously labeled approaches derive supervision from robot experience, including systems that perform adaptation onboard~\cite{2021badgr,2024onthefly,2026FLAIR}.
Real-world \cgls{rl} and model-based methods adapt controllers through policy fine-tuning, actor--critic and world-model learning, adaptive dynamics models, and differentiable simulation~\cite{smith2022keep,wu2023daydreamer,nagabandi2019adapt,pan2026learning}.
Recent continual-adaptation systems further address post-deployment changes, hidden or recurring dynamics, and hardware disturbances~\cite{domberg2026selfadapting,xing2026continual}.
Together, these works establish physical interaction and post-deployment physical adaptation as existing capabilities rather than contributions unique to this work.
Their runtime approaches span actor--critic learning and replay, learned world or dynamics models, differentiable simulation, and condition inference~\cite{smith2022keep,wu2023daydreamer,nagabandi2019adapt,pan2026learning,kumar2021rma}.
Adaptive control addresses the same broad controller-mismatch problem through online estimation and controller adjustment under uncertain or changing dynamics~\cite{astrom1995adaptive}.

Resource-aware \cgls{rl} has also been used for inference and, in some cases, training on constrained devices, including \cglspl{mcu}~\cite{szydlo2022tinyrl,2023R3,2024RLtools}.
These results show that \cgls{rl} computation can be applicable for highly resource-constrained platforms. Moreover, works such as Training on the Fly demonstrate that \cgls{odl} can also operate under deployment-time domain shift~\cite{2024onthefly}.
In contrast to these lines of work, Sparrow focuses on post-deployment controller recovery from finite event-level physical outcomes.
The recovery is achieved under explicit constraints on the adaptable parameters, retained adaptation state, and update computation.

\section{Sparrow: Formulation and Resource-Aware Design}
\label{sec:algorithm_system_design}

\subsection{Problem Formulation}
\label{sec:problem_formulation}

\begin{figure}[t]
    \centering
    \includegraphics[width=0.80\columnwidth]{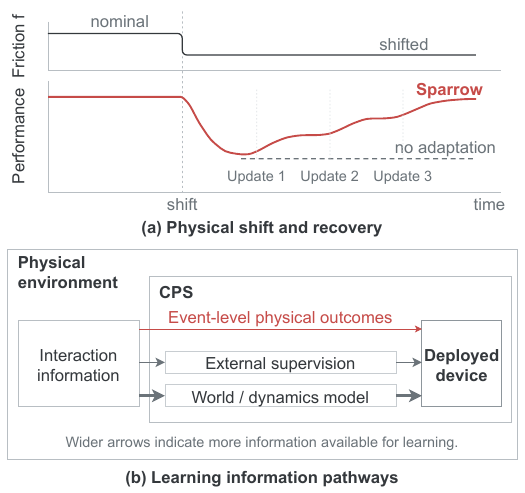}
    \caption{
    Post-deployment adaptation setting.
    (a) A persistent physical shift can degrade an initially competent controller, while intermittent Sparrow updates seek recovery.
    (b) Adaptation can rely on information pathways of different richness; Sparrow uses event-level physical outcomes as its evaluative feedback rather than external supervision or a world/dynamics model.
    }
    \label{fig:fig1}
\end{figure}

As illustrated in Fig.~\ref{fig:fig1}, we consider a \cgls{cps} with a parameterized stochastic controller that achieves satisfactory performance under nominal operating conditions but may become mismatched following a post-deployment change in the physical operating conditions.
The controller follows the policy $\pi_\theta(a\mid x)$, where $\theta$ denotes its parameters.
At time $t$, the controller observes $x_t$, samples an action $a_t\sim\pi_\theta(\cdot\mid x_t)$, and applies it to the physical system through the deployed action interface.
We define the $e$-th complete finite closed-loop interaction
$\tau_e=(x_{e,0}, a_{e,0}, \ldots, x_{e,T_e})$
as a physical event, where $T_e$ is the final time-step index of the $e$-th interaction.

Each event produces an application-observable outcome $z_e=z(\tau_e)\in\mathcal Z$.
The application partitions the outcome space $\mathcal Z$ into $K$ mutually exclusive outcome regions
$\{\mathcal Z_1,\ldots,\mathcal Z_K\}$, which define the distribution over physical outcomes as
\begin{equation}
    \boldsymbol{\mu}(\theta)
    =
    [\mu_1(\theta),\ldots,\mu_K(\theta)]^\top,
\end{equation}
where $\sum_{k=1}^{K}\mu_k(\theta)=1$ and $\mu_k(\theta)$ denotes the probability that the outcome of a physical event lies in $\mathcal Z_k$, i.e., $\mu_k(\theta)
    =
    \Pr\nolimits_{\theta}\left(z\in\mathcal Z_k\right)$.
Note that $\boldsymbol{\mu}(\theta)$ also depends on the current physical condition, treated as fixed per adaptation window and omitted from notation.

Observations, sampled policy actions, and the physical outcome of each event are locally available during adaptation.
We do not assume access to target actions, external labels, per-step rewards, or an explicit model of how the physical dynamics have changed.
Given a finite set of such events, our goal is to compute a controller-parameter update $\Delta\theta$, such that $\theta^+=\theta+\Delta\theta$, while keeping the memory and computation required during adaptation bounded.

\subsection{Outcome-Space Adaptation}
\label{sec:core_algorithm_design}

\subsubsection{Outcome-to-parameter mapping}
\begin{figure}[t]
    \centering
    \includegraphics[
        width=0.78\columnwidth
    ]{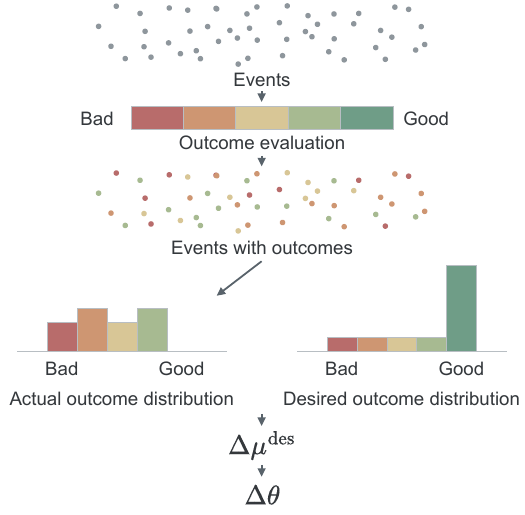}
    \caption{
    Outcome-space adaptation in Sparrow.
    Completed physical events are mapped to categorical outcomes to form an empirical outcome distribution.
    An application-defined target outcome distribution determines the desired redistribution \(\Delta\boldsymbol{\mu}^{\mathrm{des}}\), which is mapped through the local outcome--parameter sensitivity \(J\) to an update \(\Delta\theta'\) of the selected controller parameters.
    }
    \label{fig:fig2}
\end{figure}

Because a physical outcome does not directly specify a controller-parameter update, Sparrow expresses the desired behavioral change in outcome space, as illustrated in Fig.~\ref{fig:fig2}.
Let $\Delta\boldsymbol{\mu}^{\mathrm{des}}\in\mathbb{R}^K$ denote an application-defined local redistribution of outcome probability mass satisfying
$\sum_{k=1}^{K}\Delta\mu_k^{\mathrm{des}}=0$.
The local Jacobian of the outcome distribution connects this desired redistribution to a controller-parameter update as $J(\theta)
    \equiv
    \frac{\partial\boldsymbol{\mu}(\theta)}
         {\partial\theta}$.
Using a first-order local approximation around the current controller parameters, the desired redistribution is related to the parameter update by $J(\theta)\Delta\theta
    \approx
    \Delta\boldsymbol{\mu}^{\mathrm{des}}$.
The finite-event realization below specifies how to obtain this probability change and estimate its sensitivity to the selected controller parameters.

\subsection{Finite-event Realization}
Let $\theta'$ denote the subvector of controller parameters selected for adaptation, and consider $N\geq2$ physical events collected while the controller parameters $\theta$ remain fixed.
For outcome region $\mathcal Z_k$, define
$R_k=\mathbf{1}\{z(\tau)\in\mathcal Z_k\}$,
with $R_{e,k}$ denoting its realization for event $e$.
The empirical outcome probability is
$\widehat{\mu}_k=N^{-1}\sum_{e=1}^{N}R_{e,k}$, and
$\widehat{\boldsymbol{\mu}}
=[\widehat{\mu}_1,\ldots,\widehat{\mu}_K]^\top$. For event $e$, the trajectory policy score with respect to $\theta'$ is
\begin{equation}
    s_e
    =
    \sum_{t=0}^{T_e-1}
    \nabla_{\theta'}
    \log\pi_\theta(a_{e,t}\mid x_{e,t}).
\end{equation}
Here $a_{e,t}$ is the stochastic action drawn from the policy before any deterministic transformation by the deployed action interface.
Assuming that the event-initialization distribution is independent of $\theta$ and that the physical transition process depends on $\theta$ only through policy-generated actions, the second relation in~\eqref{eq:score_identity} follows from the standard likelihood-ratio, or score-function, identity and its policy-gradient formulation~\cite{glynn1990likelihood,williams1992reinforce,sutton2000policygradient}.
\begin{equation}
    \qquad
    J'_k(\theta)
    \equiv
    \frac{\partial\mu_k(\theta)}
         {\partial\theta'}
    =
    \mathbb{E}_\theta
    \!\left[
        R_k s^\top
    \right].
    \label{eq:score_identity}
\end{equation}
Under the same regularity conditions, the policy score has zero mean, so
$J'_k=\operatorname{Cov}_\theta(R_k,s)$.
With
$\bar{s}=N^{-1}\sum_{e=1}^{N}s_e$,
Sparrow estimates each row over the fixed-policy event window as
\begin{equation}
    \widehat{J}'_k
    =
    \frac{1}{N-1}
    \sum_{e=1}^{N}
    \left(
        R_{e,k}
        -
        \widehat{\mu}_k
    \right)
    \left(
        s_e
        -
        \bar{s}
    \right)^\top .
    \label{eq:finite_event_jacobian}
\end{equation}
Stacking the rows gives the restricted finite-event sensitivity $\widehat{J}'$.

At update time, the application provides a valid target outcome distribution
$\boldsymbol{\mu}^{\mathrm{tar}}$.
Sparrow first defines the desired change in the empirical outcome distribution as
\begin{equation}
\Delta\boldsymbol{\mu}^{\mathrm{des}}
    =
    \alpha
    \left(
        \boldsymbol{\mu}^{\mathrm{tar}}
        -
        \widehat{\boldsymbol{\mu}}
    \right),
\end{equation}
where $0<\alpha\leq1$.
This choice moves the empirical distribution toward the target by a fraction \(\alpha\).
In particular, $\widehat{\boldsymbol{\mu}}+\Delta\boldsymbol{\mu}^{\mathrm{des}}=(1-\alpha)\widehat{\boldsymbol{\mu}}+\alpha\boldsymbol{\mu}^{\mathrm{tar}}$, which remains a valid probability distribution because it is a convex combination of two valid probability distributions.
The desired outcome change is then mapped to the selected controller parameters through the estimated restricted sensitivity
\begin{equation}
\widetilde{\Delta\theta}'
    =
    \widehat{J}'^{\,\dagger}
    \Delta\boldsymbol{\mu}^{\mathrm{des}}
\end{equation}
where $\widehat{J}'^{\,\dagger}$ is computed using a truncated \cgls{svd}, yielding the minimum-norm least-squares solution in the retained singular subspace~\cite{golub2013matrix}.
Finally, to prevent excessively large parameter changes, Sparrow bounds the norm of the resulting update as
\begin{equation}
    \Delta\theta'=
    \widetilde{\Delta\theta}'
    \min
    \left(
        1,
        \frac{\rho_{\max}}
             {\left\|\widetilde{\Delta\theta}'\right\|_2}
    \right).
\label{eq:finite_event_update}
\end{equation}
Thus, the pseudoinverse determines the update direction and magnitude for the desired change in outcomes, while the norm cap limits the size of the applied update.
The latter is used to stabilize the update and is not part of the likelihood-ratio sensitivity estimator.
The full controller update is $\Delta\theta'$ on selected parameters and zero elsewhere.

\subsection{Resource-Aware System Design}
\label{sec:system_design}

\begin{figure}[t]
    \centering
    \includegraphics[width=0.98\columnwidth]{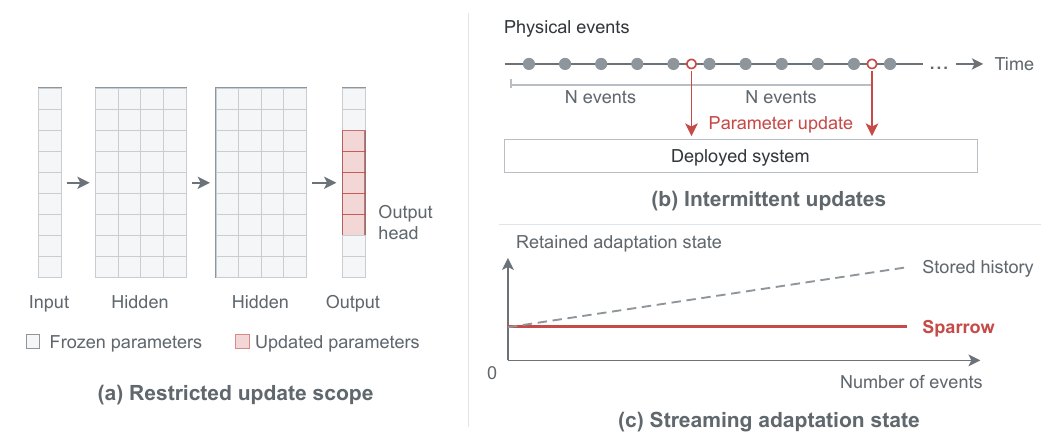}
    \caption{
    Resource-aware realization of Sparrow.
    (a) Only a selected subset of controller parameters is adapted.
    (b) Controller parameters remain fixed within each \(N\)-event window and are updated once at the window boundary.
    (c) Sparrow retains streaming statistics rather than complete event histories, so the retained adaptation state does not grow with window length.
    }
    \label{fig:fig3}
\end{figure}

Figure~\ref{fig:fig3} shows Sparrow's restricted update scope, streaming sufficient statistics, and intermittent updates.

\subsubsection{Restricted update scope}
Only the selected parameter subvector $\theta'$ is adapted, while the remaining controller parameters remain fixed.
This reduces both the policy-score dimension and the number of sensitivity columns from $\dim(\theta)$ to $\dim(\theta')$.
Section~\ref{sec:experimental_evaluation} specifies the evaluated update scopes.

\subsubsection{Streaming adaptation state}
During each event, Sparrow accumulates $s_e$ online.
Within the adaptation window, it retains only the outcome counts, the total score sum, and the outcome-conditioned score sums needed to recover $\widehat{\boldsymbol{\mu}}$ and $\widehat{J}'$.
Once these sufficient statistics are accumulated, observation–action trajectories and event scores are discarded.
The size of the retained adaptation state depends on $K$ and $\dim(\theta')$, rather than on the event length or stored-trajectory count.

For Sparrow, $\theta'$ contains only the final Gaussian action-mean-head parameters of the neural-network controller.
Their policy-score components are obtained analytically from the head input, Gaussian action-distribution parameters, and sampled action already available during controller execution, without backpropagating through earlier network layers.
This realization requires no second network forward pass, stored trajectories, persistent optimizer state, backpropagation gradient buffers, backward pass, critic, or learned dynamics model.

\subsubsection{Intermittent updates}
The controller parameters remain fixed while each window of $N$ physical events is collected.
At the end of each window, Sparrow computes one bounded parameter update, applies $\theta^+=\theta+\Delta\theta$, resets the streaming adaptation state, and resumes deployment.
Keeping the controller fixed within a window ensures that all events in a sensitivity estimate share the same policy parameters.

\section{Experimental Evaluation}
\label{sec:experimental_evaluation}

We evaluate Sparrow's performance and resource efficiency on three control benchmarks and an STM32L4 \cgls{hil} implementation.
We use MetaDrive as the primary experimental environment for studying adaptation under persistent tire-road friction shifts, including the effects of mismatch severity, available physical experience, update cadence, and adaptation-state requirements~\cite{li2023metadrive}.
The STM32L4 \cgls{hil} experiment evaluates whether the complete controller-inference and parameter-update path can run on a resource-constrained \cgls{mcu} and recover closed-loop performance.
Finally, we study the applicability of outcome-based adaptation beyond the previously considered environments by evaluating it on BipedalWalker~\cite{towers2025gymnasium} for robotic locomotion and Gym Electric Motor (GEM)~\cite{balakrishna2021gem} for electric-drive control.

To assess adaptation to changes in road conditions, we consider a controller initially trained in MetaDrive at a nominal tire--road friction of $f=0.90$.
Under nominal conditions, the controller achieves $74.8\%$ success on the same $1000$-episode evaluation set used for the shifted conditions, with stochastic action sampling.
We then reduce the friction to $f\in\{0.80,0.76,0.70\}$, where lower values represent more severe mismatches, and keep the selected value fixed throughout adaptation and evaluation.
Similar persistent friction changes have been considered in real-vehicle adaptation studies~\cite{domberg2026selfadapting}.

Each episode constitutes one physical event, which is assigned to one of five mutually exclusive outcomes, including success, incomplete, other termination, out-of-road, or collision.
Among these outcomes, success is specified by the destination-arrival flag, incomplete denotes a maximum-step or truncated episode, out-of-road is identified by the road-departure flag, and collision corresponds to any crash flag.
Other termination includes the remaining terminated episodes.
When there are multiple terminal conditions at the same time, collision takes precedence over out-of-road, followed by other termination, incomplete, and success.
We use the same classification for all friction settings and learning seeds.
We set $\boldsymbol{\mu}^{\mathrm{tar}}=[1,0,0,0,0]^{\top}$ and use $\alpha=0.7$, $\rho_{\max}=0.01$, and a relative \cgls{svd} cutoff of $10^{-8}$.
Sparrow computes its updates from observations, sampled actions, and completed-event outcomes, without accessing MetaDrive's per-step reward.

We compare Sparrow with a non-adapting baseline, denoted Frozen, two \cgls{ppo} adaptation baselines, \cgls{ppo}-online and \cgls{ppo}-intermittent, and two parameter-scope controls, Sparrow-last-layer and Sparrow-all-parameters.
All methods start from the same checkpoint pretrained using \cgls{ppo} under nominal MetaDrive dynamics~\cite{schulman2017ppo}.
The stochastic actor is a multilayer perceptron (MLP) with a $35$--$256$--$256$--$4$ architecture and $76{,}036$ parameters.
The three Sparrow variants expose $514$, $1{,}028$, and $76{,}036$ actor parameters, respectively; Sparrow updates only the $514$ parameters of the action-mean head and therefore leaves the policy log standard deviation fixed.
Actions are sampled stochastically during adaptation and final evaluation.

The \cgls{ppo} baselines are references for reward-privileged adaptation.
They use the MetaDrive per-step reward and restore the critic and optimizer states associated with the common initial actor.
\cgls{ppo}-online updates after each completed event, while \cgls{ppo}-intermittent updates at the same physical-event window boundaries as Sparrow.
Both methods use $\gamma=0.99$, generalized advantage estimation (GAE) of $\lambda=0.95$, a \cgls{ppo} clipping of $0.2$, actor and critic learning rates of $3\times10^{-4}$ and $10^{-3}$, four epochs, a minibatch size of $2048$, and per-update advantage normalization.

\begin{figure*}[t]
    \centering
    \includegraphics[width=0.91\textwidth]{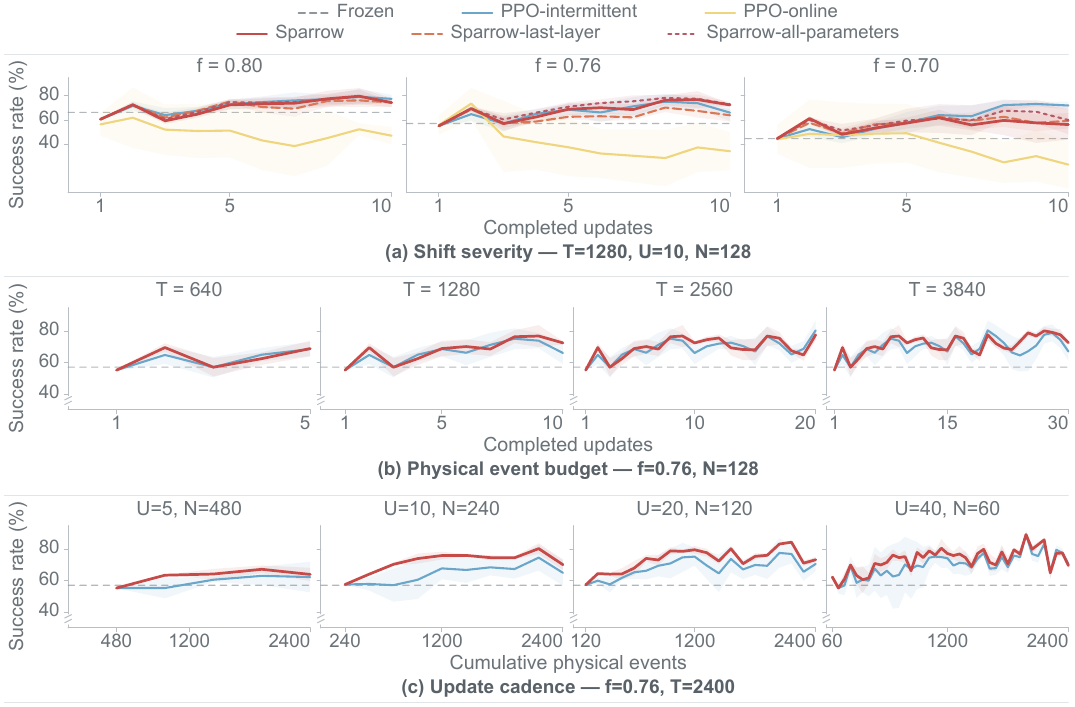}
    \caption{
    MetaDrive adaptation under persistent post-deployment tire--road friction shifts.
    Rows vary (a) friction severity, (b) physical-event budget, and (c) update cadence.
    Here, $f$ denotes tire--road friction and $T$ total physical events used for adaptation; for intermittent methods, $U$ and $N$ denote total updates and events per update.
    Sparrow-last-layer and Sparrow-all-parameters use the same update with larger adaptive actor-parameter scopes; these and \cgls{ppo}-online appear only in (a).
    Curves show success per plotted physical-event window over five paired learning seeds (shading: $\pm$ sample SD); endpoint comparisons in the text use a separate $1000$-event final evaluation.
    In (a), update counts refer to intermittent methods; \cgls{ppo}-online is shown at the corresponding physical-event boundaries.
    }
    \label{fig:metadrive_performance}
\end{figure*}

\cref{fig:metadrive_performance} shows the effects of friction severity, physical-event budget, and update cadence on adaptation performance.
Mean success within each plotted physical-event window for five paired learning seeds is reported.
For quantitative endpoint comparisons, we evaluate the final checkpoints on the same $1000$-event evaluation bank, with environment and stochastic action-sampling seeds paired across methods.

We first examine recovery across the three friction severities in \cref{fig:metadrive_performance}(a).
Sparrow improves success over Frozen by $9.26$--$18.04$ percentage points across these conditions.
Compared with \cgls{ppo}-intermittent, its mean success rate is $2.42$ percentage points lower at $f=0.80$, $2.70$ points higher at $f=0.76$, and $8.06$ points lower at $f=0.70$.
\cgls{ppo}-online performs below Frozen on average at all three severities.
Using larger adaptive actor-parameter scopes does not produce monotonic gains across the three severities.

We also evaluate how recovery depends on the amount of physical experience available for adaptation.
\cref{fig:metadrive_performance}(b) fixes the friction at $f=0.76$ and the update cadence at $128$ events per update, while varying the total learning budget from $640$ to $3840$ events.
Across these budgets, Sparrow improves success over Frozen by $10.00$--$17.56$ percentage points, and its mean success is never more than 4.14 percentage points below that of PPO-intermittent. The improvement is therefore not specific to a single choice of event budget.

At a fixed budget of $2400$ events, Fig.~\ref{fig:metadrive_performance}(c) shows that adaptation performance depends on how physical experience is distributed across updates.
Increasing the update frequency from very sparse schedules improves performance, but further increases do not produce monotonic gains.

\begin{table}[t]
\centering
\caption{MetaDrive adaptation requirements beyond the deployed actor.
Memory is adaptation-state accounting, not total RAM.}
\label{tab:metadrive_resources}
\small
\begin{tabular}{lcc}
\toprule
 & Sparrow & \cgls{ppo}-intermittent \\
\midrule
Adaptive actor parameters & 514 & 76,036 \\
Adaptation state & 88.7 KiB & 6.808 MiB \\
Critic & No & Yes \\
Persistent optimizer state & No & Yes \\
Retained learning trajectories & No & Yes \\
Backward pass & No & Yes \\
\bottomrule
\end{tabular}
\end{table}

In \cref{tab:metadrive_resources}, Sparrow requires $88.7$~KiB of adaptation state, versus $6.808$~MiB for \cgls{ppo}-intermittent.
Thus, \cgls{ppo}-intermittent requires $78.6\times$ as much accounted adaptation-state memory, while Sparrow remains within $4.14$ percentage points of it in mean success across the event budgets in \cref{fig:metadrive_performance}(b).

We deploy Sparrow on an STM32L476RG in a synchronous MetaDrive \cgls{hil} configuration at $f = 0.76$.
The host simulates the plant, providing observations and completed-event outcome IDs without per-step rewards, gradients, target actions, or parameter updates.
Both actor inference and the complete adaptation process run on the \cgls{mcu}.
This includes score and streaming-statistic accumulation, Jacobian estimation, the bounded solve, and application of the parameter update.
The desired redistribution is computed locally using the observed outcome statistics and a preconfigured target distribution.

Using the final MetaDrive adaptation configuration, we perform ten consecutive 256-event learning windows, for 2560 physical learning events and ten on-\cgls{mcu} updates.
Checkpoints 0--10 are evaluated on the same fixed 1000-event common bank, excluding those events from adaptation.
This is one complete end-to-end \cgls{hil} adaptation run.

\begin{figure}[t]
    \centering
    \includegraphics[width=0.99\columnwidth]{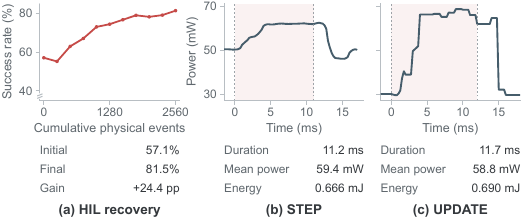}
    \caption{
    \cGls{hil} recovery and STM32L476 target-\cgls{mcu} power measurements.
    (a) Success on the fixed $1000$-event bank over ten on-\cgls{mcu} updates.
    (b) Representative STEP trace covering controller inference and streaming adaptation.
    (c) Representative complete intermittent-UPDATE trace.
    For (b) and (c), Otii Arc measures the isolated target-\cgls{mcu} VDD rail, with shaded areas showing the GPIO-defined integration windows.
    The traces are representative with the reported duration, mean power, and energy corresponding to aggregate values.
    }
    \label{fig:hil_power}
\end{figure}

\cref{fig:hil_power} shows the complete \cgls{hil} adaptation trajectory.
The success rate increases from $57.1\%$ before adaptation to $81.5\%$ after ten updates computed on the \cgls{mcu}. This corresponds to a gain of $24.4$ percentage points, while out-of-road outcomes decrease from $42.1\%$ to $18.5\%$.
Despite a small initial decline and a later fluctuation, the final checkpoint achieves the highest success rate.
\cref{tab:hil_resources} summarizes the STM32L4 memory, execution-time, and power measurements.

\begin{table}[t]
\centering
\caption{STM32L4 \cgls{hil} resources, timing, and power.
Power and energy are measured on the isolated target-\cgls{mcu} VDD rail.}
\label{tab:hil_resources}
\small
\begin{tabular}{lr}
\toprule
Metric & Measurement \\
\midrule
Conservative peak SRAM & $54{,}248$ B \\
Runtime dynamic allocation & $0$ B \\
\midrule
Inference & $10.850$ ms/step \\
Streaming adaptation & $0.319$ ms/step \\
\cgls{mcu}-timed STEP & $11.199$ ms/step \\
\cgls{mcu}-timed UPDATE & $10.818$ ms/update \\
\midrule
STEP mean power & $59.399$ mW \\
STEP energy & $0.66624\pm0.02337$ mJ \\
UPDATE mean power & $58.777\pm0.150$ mW \\
UPDATE energy & $0.689508\pm0.004619$ mJ \\
\bottomrule
\end{tabular}
\end{table}

The $54{,}248$-B SRAM value is a conservative peak estimate obtained by replacing the reserved $8192$-B main stack in the $59{,}136$-B linked SRAM reservation with its measured $3304$-B high-water mark; runtime dynamic allocation is zero.
This firmware-level estimate differs from the reference-software accounting in Table~\ref{tab:metadrive_resources} because the \cgls{mcu} uses compact \texttt{float32}/\texttt{uint32} fixed-layout state and an in-place solver.

STEP timing is measured over $757{,}993$ \cgls{hil} control steps.
The intermittent UPDATE is dominated by the $8.084$-ms solver, with total UPDATE time of $8.806$--$12.240$~ms.
Total STEP timing includes \cgls{mcu}-local orchestration/bookkeeping; total UPDATE timing includes control overhead and streaming-window reset.
These costs support adapting $514/76{,}036$ actor parameters ($0.68\%$) without a backward pass or persistent optimizer state.
Electrical statistics in \cref{fig:hil_power} aggregate $69{,}692$ complete STEP pulses.
For UPDATE, three independently accumulated $256$-event adaptation states are each measured ten times using the identical pre-update workload, with energy computed over the GPIO-defined integration window, which averages $11.7$~ms.

Beyond MetaDrive, we examine whether Sparrow extends to other control tasks.
We consider robotic locomotion in BipedalWalker-v3 and electric-drive control in GEM, each with its own physical disturbance and outcome definition.
For locomotion, we use Gymnasium BipedalWalker-v3~\cite{towers2025gymnasium} with the public Stable-Baselines3 RL-Zoo \cgls{ppo} checkpoint~\cite{raffin2020rlzoo}, adapting only its $260$ action-mean-head parameters.
The actor achieves $92\%$ success under nominal conditions before a ground-friction scale of $0.335$ is applied.
Each episode corresponds to one physical event.
We classify each episode as either successful completion or one of four failure categories according to its progress.
Success is the target outcome.
We use neither the reward nor the auxiliary fallen indicator to compute the update.
We retain the MetaDrive update settings and collect $320$ learning events over five windows of $64$ events each.
Across five fresh adaptation seeds evaluated on a paired $256$-event bank, the mean success rate increases from $52.34\%$ to $59.45\pm2.81\%$.
This corresponds to a gain of $7.11\pm2.81$ percentage points, with all five seeds improving over Frozen.

We also evaluate Sparrow in GEM~\cite{balakrishna2021gem} to assess adaptation beyond robotics, using the \texttt{Cont-SC-PermExDc-v0} environment.
The mechanical load increases from $10$ to $27.4$~Nm at a reference speed of $200$~rad/s.
Each physical event lasts about $100$~ms. At the end of the event, its tail-speed deviation determines which one of five outcomes applies.
The target is the central healthy region.
Sparrow receives neither the load identity nor the GEM reward. It adapts only three action-mean parameters, using three $32$-event windows, totaling $96$ learning events.
For the ten fresh adaptation seeds, the healthy-outcome probability increases from $32.5\pm4.25\%$ to $95.5\pm5.50\%$, with none of the runs showing a decrease.
The corresponding mean tail speed changes only from $191.960$ to $192.175$~rad/s.
This indicates that most of the categorical gain comes from probability mass moving across the healthy boundary defined by the application.
However, the initial controller is designed for the nominal operating point and is not taken from a released pretrained \cgls{rl} checkpoint.
Therefore, we consider this result as supporting evidence for electric-drive control.

\section{Conclusion}

We presented Sparrow, a resource-aware algorithm-system co-design framework for post-deployment adaptation under shifts in the physical environment.
It formulates desired adaptation as probability-mass redistribution in outcome space and maps it to controller-parameter updates through local sensitivity.
With restricted update scope, streaming sufficient statistics, and intermittent updates, Sparrow demonstrated performance recovery across three control benchmarks; with actor inference and complete adaptation computation on an STM32L476RG, closed-loop \cgls{hil} success increased from 57.1\% to 81.5\%.

\section*{Acknowledgment}

\paragraph*{AI Acknowledgment}
OpenAI ChatGPT was used throughout the preparation of this article for editing, drafting, restructuring, information retrieval, and code generation.
All generated code was reviewed, tested, and validated by the authors.
All substantive ideas, analyses, and conclusions remain the responsibility of the authors.

\bibliographystyle{IEEEtran}
\bibliography{references}

@article{2026FLAIR,
  author  = {Allard, Maxime and Flageat, Manon and Lim, Bryan and Cully, Antoine},
  title   = {Getting Robots Back on Track by Reconstituting Control in Unexpected Situations with Online Learning},
  journal = {Nature Communications},
  volume  = {17},
  pages   = {3715},
  year    = {2026},
  doi     = {10.1038/s41467-026-70256-y}
}

@article{2024onthefly,
  author  = {Cereda, Elia and Giusti, Alessandro and Palossi, Daniele},
  title   = {Training on the Fly: On-Device Self-Supervised Learning Aboard Nano-Drones Within 20 {mW}},
  journal = {IEEE Transactions on Computer-Aided Design of Integrated Circuits and Systems},
  volume  = {43},
  number  = {11},
  pages   = {3685--3695},
  month   = nov,
  year    = {2024},
  doi     = {10.1109/TCAD.2024.3447208}
}

@inproceedings{2022selftrain,
  author    = {Liu, Jinhao and Yu, Xiaofan and Rosing, Tajana},
  title     = {Self-Train: Self-Supervised On-Device Training for Post-Deployment Adaptation},
  booktitle = {2022 IEEE International Conference on Smart Internet of Things (SmartIoT)},
  pages     = {161--168},
  year      = {2022},
  publisher = {IEEE},
  doi       = {10.1109/SMARTIOT55134.2022.00034}
}

@article{2021badgr,
  author  = {Kahn, Gregory and Abbeel, Pieter and Levine, Sergey},
  title   = {{BADGR}: An Autonomous Self-Supervised Learning-Based Navigation System},
  journal = {IEEE Robotics and Automation Letters},
  volume  = {6},
  number  = {2},
  pages   = {1312--1319},
  month   = apr,
  year    = {2021},
  doi     = {10.1109/LRA.2021.3057023}
}

@article{2024RLtools,
  author  = {Eschmann, Jonas and Albani, Dario and Loianno, Giuseppe},
  title   = {{RLtools}: A Fast, Portable Deep Reinforcement Learning Library for Continuous Control},
  journal = {Journal of Machine Learning Research},
  volume  = {25},
  number  = {301},
  pages   = {1--19},
  year    = {2024},
  url     = {https://jmlr.org/papers/v25/24-0248.html}
}

@inproceedings{2023LifeLearner,
  author    = {Kwon, Young D. and Chauhan, Jagmohan and Jia, Hong and Venieris, Stylianos I. and Mascolo, Cecilia},
  title     = {{LifeLearner}: Hardware-Aware Meta Continual Learning System for Embedded Computing Platforms},
  booktitle = {Proceedings of the 21st ACM Conference on Embedded Networked Sensor Systems},
  series    = {SenSys '23},
  pages     = {138--151},
  year      = {2023},
  publisher = {Association for Computing Machinery},
  doi       = {10.1145/3625687.3625804}
}

@inproceedings{2023R3,
  author    = {Li, Zexin and Samanta, Aritra and Li, Yufei and Soltoggio, Andrea and Kim, Hyoseung and Liu, Cong},
  title     = {{$R^3$}: On-Device Real-Time Deep Reinforcement Learning for Autonomous Robotics},
  booktitle = {2023 IEEE Real-Time Systems Symposium (RTSS)},
  pages     = {131--144},
  year      = {2023},
  publisher = {IEEE},
  doi       = {10.1109/RTSS59052.2023.00021}
}

@article{glynn1990likelihood,
  author  = {Glynn, Peter W.},
  title   = {Likelihood Ratio Gradient Estimation for Stochastic Systems},
  journal = {Communications of the ACM},
  volume  = {33},
  number  = {10},
  pages   = {75--84},
  year    = {1990},
  doi     = {10.1145/84537.84552}
}

@article{williams1992reinforce,
  author  = {Williams, Ronald J.},
  title   = {Simple Statistical Gradient-Following Algorithms for Connectionist Reinforcement Learning},
  journal = {Machine Learning},
  volume  = {8},
  number  = {3--4},
  pages   = {229--256},
  year    = {1992},
  doi     = {10.1007/BF00992696}
}

@inproceedings{sutton2000policygradient,
  author    = {Sutton, Richard S. and McAllester, David and Singh, Satinder and Mansour, Yishay},
  title     = {Policy Gradient Methods for Reinforcement Learning with Function Approximation},
  booktitle = {Advances in Neural Information Processing Systems 12},
  pages     = {1057--1063},
  year      = {2000},
  publisher = {MIT Press}
}

@article{li2023metadrive,
  author  = {Li, Quanyi and Peng, Zhenghao and Feng, Lan and Zhang, Qihang and Xue, Zhenghai and Zhou, Bolei},
  title   = {{MetaDrive}: Composing Diverse Driving Scenarios for Generalizable Reinforcement Learning},
  journal = {IEEE Transactions on Pattern Analysis and Machine Intelligence},
  volume  = {45},
  number  = {3},
  pages   = {3461--3475},
  year    = {2023},
  doi     = {10.1109/TPAMI.2022.3190471}
}

@misc{schulman2017ppo,
  author        = {Schulman, John and Wolski, Filip and Dhariwal, Prafulla and Radford, Alec and Klimov, Oleg},
  title         = {Proximal Policy Optimization Algorithms},
  year          = {2017},
  howpublished  = {arXiv preprint arXiv:1707.06347},
  eprint        = {1707.06347},
  archiveprefix = {arXiv},
  primaryclass  = {cs.LG}
}

@book{golub2013matrix,
  author    = {Golub, Gene H. and Van Loan, Charles F.},
  title     = {Matrix Computations},
  edition   = {4},
  publisher = {Johns Hopkins University Press},
  year      = {2013}
}

@inproceedings{lin2022ondevice,
  author    = {Lin, Ji and Zhu, Ligeng and Chen, Wei-Ming and Wang, Wei-Chen and Gan, Chuang and Han, Song},
  title     = {On-Device Training Under {256KB} Memory},
  booktitle = {Advances in Neural Information Processing Systems},
  volume    = {35},
  pages     = {22941--22954},
  year      = {2022}
}

@inproceedings{kwon2024tinytrain,
  author    = {Kwon, Young D. and Li, Rui and Venieris, Stylianos and Chauhan, Jagmohan and Lane, Nicholas Donald and Mascolo, Cecilia},
  title     = {{TinyTrain}: Resource-Aware Task-Adaptive Sparse Training of {DNN}s at the Data-Scarce Edge},
  booktitle = {Proceedings of the 41st International Conference on Machine Learning},
  series    = {Proceedings of Machine Learning Research},
  volume    = {235},
  pages     = {25812--25843},
  year      = {2024},
  publisher = {PMLR}
}

@article{pan2026learning,
  author  = {Pan, Jiahe and Xing, Jiaxu and Reiter, Rudolf and Zhai, Yifan and Aljalbout, Elie and Scaramuzza, Davide},
  title   = {Learning on the Fly: Rapid Policy Adaptation via Differentiable Simulation},
  journal = {IEEE Robotics and Automation Letters},
  volume  = {11},
  number  = {3},
  pages   = {3542--3549},
  year    = {2026},
  doi     = {10.1109/LRA.2026.3655300}
}

@inproceedings{cai2020tinytl,
  author    = {Cai, Han and Gan, Chuang and Zhu, Ligeng and Han, Song},
  title     = {{TinyTL}: Reduce Memory, Not Parameters for Efficient On-Device Learning},
  booktitle = {Advances in Neural Information Processing Systems},
  volume    = {33},
  year      = {2020}
}

@inproceedings{zhu2023pockengine,
  author    = {Zhu, Ligeng and Hu, Lanxiang and Lin, Ji and Wang, Wei-Chen and Chen, Wei-Ming and Gan, Chuang and Han, Song},
  title     = {{PockEngine}: Sparse and Efficient Fine-tuning in a Pocket},
  booktitle = {56th Annual IEEE/ACM International Symposium on Microarchitecture (MICRO)},
  pages     = {1381--1394},
  year      = {2023},
  doi       = {10.1145/3613424.3614307}
}

@inproceedings{ren2021tinyol,
  author    = {Ren, Haoyu and Anicic, Darko and Runkler, Thomas A.},
  title     = {{TinyOL}: {TinyML} with Online-Learning on Microcontrollers},
  booktitle = {2021 International Joint Conference on Neural Networks (IJCNN)},
  pages     = {1--8},
  year      = {2021},
  doi       = {10.1109/IJCNN52387.2021.9533927}
}

@inproceedings{wu2023daydreamer,
  author    = {Wu, Philipp and Escontrela, Alejandro and Hafner, Danijar and Abbeel, Pieter and Goldberg, Ken},
  title     = {DayDreamer: World Models for Physical Robot Learning},
  booktitle = {Proceedings of The 6th Conference on Robot Learning},
  series    = {Proceedings of Machine Learning Research},
  volume    = {205},
  pages     = {2226--2240},
  year      = {2023},
  publisher = {PMLR}
}

@inproceedings{smith2022keep,
  author    = {Smith, Laura and Kew, J. Chase and Peng, Xue Bin and Ha, Sehoon and Tan, Jie and Levine, Sergey},
  title     = {Legged Robots that Keep on Learning: Fine-Tuning Locomotion Policies in the Real World},
  booktitle = {2022 International Conference on Robotics and Automation (ICRA)},
  pages     = {1593--1599},
  year      = {2022},
  doi       = {10.1109/ICRA46639.2022.9812166}
}

@inproceedings{nagabandi2019adapt,
  author    = {Nagabandi, Anusha and Clavera, Ignasi and Liu, Simin and Fearing, Ronald S. and Abbeel, Pieter and Levine, Sergey and Finn, Chelsea},
  title     = {Learning to Adapt in Dynamic, Real-World Environments through Meta-Reinforcement Learning},
  booktitle = {International Conference on Learning Representations},
  year      = {2019}
}

@misc{domberg2026selfadapting,
  author        = {Domberg, Fabian and Schildbach, Georg},
  title         = {Self-adapting Robotic Agents through Online Continual Reinforcement Learning with World Model Feedback},
  year          = {2026},
  howpublished  = {arXiv preprint arXiv:2603.04029},
  eprint        = {2603.04029},
  archiveprefix = {arXiv},
  primaryclass  = {cs.RO},
  doi           = {10.48550/arXiv.2603.04029}
}

@misc{xing2026continual,
  author        = {Xing, Jiaxu and Zhu, Zhiyuan and Ren, Yunfan and Geles, Ismail and Zhai, Yifan and Reiter, Rudolf and Scaramuzza, Davide},
  title         = {Continual Robot Policy Learning via Variational Neural Dynamics},
  year          = {2026},
  howpublished  = {arXiv preprint arXiv:2606.27353},
  eprint        = {2606.27353},
  archiveprefix = {arXiv},
  primaryclass  = {cs.RO},
  doi           = {10.48550/arXiv.2606.27353}
}

@inproceedings{szydlo2022tinyrl,
  author    = {Szydlo, Tomasz and Jayaraman, Prem Prakash and Li, Yinhao and Morgan, Graham and Ranjan, Rajiv},
  title     = {{TinyRL}: Towards Reinforcement Learning on Tiny Embedded Devices},
  booktitle = {Proceedings of the 31st ACM International Conference on Information \& Knowledge Management},
  pages     = {4985--4988},
  year      = {2022},
  doi       = {10.1145/3511808.3557206}
}

@inproceedings{kumar2021rma,
  author    = {Kumar, Ashish and Fu, Zipeng and Pathak, Deepak and Malik, Jitendra},
  title     = {{RMA}: Rapid Motor Adaptation for Legged Robots},
  booktitle = {Proceedings of Robotics: Science and Systems},
  year      = {2021},
  doi       = {10.15607/RSS.2021.XVII.011}
}

@book{astrom1995adaptive,
  author    = {{\AA}str{\"o}m, Karl Johan and Wittenmark, Bj{\"o}rn},
  title     = {Adaptive Control},
  edition   = {2},
  publisher = {Addison-Wesley},
  year      = {1995},
  isbn      = {0-201-55866-1}
}

@inproceedings{towers2025gymnasium,
  author    = {Towers, Mark and Kwiatkowski, Ariel and Balis, John U. and De Cola, Gianluca and Deleu, Tristan and Goul{\~a}o, Manuel and Kallinteris, Andreas and Krimmel, Markus and KG, Arjun and Perez-Vicente, Rodrigo and Terry, Jordan K. and Pierr{\'e}, Andrea and Schulhoff, Sander and Tai, Jun Jet and Tan, Hannah and Younis, Omar G.},
  title     = {Gymnasium: A Standard Interface for Reinforcement Learning Environments},
  booktitle = {Advances in Neural Information Processing Systems},
  volume    = {38},
  year      = {2025},
  doi       = {10.52202/085713-4916}
}

@article{balakrishna2021gem,
  author  = {Balakrishna, Praneeth and Book, Gerrit and Kirchg{\"a}ssner, Wilhelm and Schenke, Maximilian and Traue, Arne and Wallscheid, Oliver},
  title   = {gym-electric-motor (GEM): A Python toolbox for the simulation of electric drive systems},
  journal = {Journal of Open Source Software},
  volume  = {6},
  number  = {58},
  pages   = {2498},
  year    = {2021},
  doi     = {10.21105/joss.02498}
}

@misc{raffin2020rlzoo,
  author       = {Antonin Raffin},
  title        = {{RL Baselines3 Zoo}},
  year         = {2020},
  publisher    = {GitHub},
  journal      = {GitHub repository},
  howpublished = {\url{https://github.com/DLR-RM/rl-baselines3-zoo}}
}

@inproceedings{date2022xst,
  author    = {Zhang, Fan and Yang, Li and Meng, Jian and Seo, Jae-Sun and Cao, Yu and Fan, Deliang},
  title     = {{XST}: A Crossbar Column-wise Sparse Training for Efficient Continual Learning},
  booktitle = {2022 Design, Automation \& Test in Europe Conference \& Exhibition (DATE)},
  pages     = {48--51},
  year      = {2022},
  doi       = {10.23919/DATE54114.2022.9774660}
}

@inproceedings{date2023chameleon,
  author    = {Aggarwal, Shivam and Binici, Kuluhan and Mitra, Tulika},
  title     = {Chameleon: Dual Memory Replay for Online Continual Learning on Edge Devices},
  booktitle = {2023 Design, Automation \& Test in Europe Conference \& Exhibition (DATE)},
  pages     = {1--6},
  year      = {2023},
  doi       = {10.23919/DATE56975.2023.10137046}
}

@inproceedings{date2024ofscil,
  author    = {Wibowo, Yoga Esa and Cioflan, Cristian and Ingolfsson, Thorir Mar and Hersche, Michael and Zhao, Leo and Rahimi, Abbas and Benini, Luca},
  title     = {12 {mJ} Per Class On-Device Online Few-Shot Class-Incremental Learning},
  booktitle = {2024 Design, Automation \& Test in Europe Conference \& Exhibition (DATE)},
  pages     = {1--6},
  year      = {2024},
  doi       = {10.23919/DATE58400.2024.10546598}
}

@inproceedings{date2025condensation,
  author    = {Xu, Gelei and Tang, Ningzhi and Xia, Jun and Qin, Ruiyang and Jin, Wei and Shi, Yiyu},
  title     = {Enabling Memory-Efficient On-Device Learning via Dataset Condensation},
  booktitle = {2025 Design, Automation \& Test in Europe Conference (DATE)},
  pages     = {1--7},
  year      = {2025},
  doi       = {10.23919/DATE64628.2025.10992874}
}

@inproceedings{date2026loraedge,
  author    = {Kwak, Hyunseok and Lee, Kyeongwon and Lee, Jae-Jin and Lee, Woojoo},
  title     = {{LoRA-Edge}: Tensor-Train-Assisted {LoRA} for Practical {CNN} Fine-Tuning on Edge Devices},
  booktitle = {2026 Design, Automation \& Test in Europe Conference (DATE)},
  pages     = {1--7},
  year      = {2026},
  doi       = {10.23919/DATE69613.2026.11539617}
}

\end{document}